\documentclass[letterpaper]{article} 
\usepackage[preprint]{aaai2027}  
\usepackage[hyphens]{url}  
\usepackage{graphicx} 
\usepackage{natbib}  
\usepackage{caption} 
\usepackage{algorithm}
\usepackage{algorithmic}
\usepackage{xspace}
\usepackage{lipsum}
\usepackage{multirow}
\usepackage{newfloat}
\usepackage{listings}
\usepackage{tikz}
\usepackage{amsmath} 

\DeclareCaptionStyle{ruled}{labelfont=normalfont,labelsep=colon,strut=off} 
\floatstyle{ruled}
\newfloat{listing}{tb}{lst}{}
\floatname{listing}{Listing}

\usepackage{booktabs}

\newcommand{\name}{Frugal-GS\xspace}
\newcommand*\circled[1]{\tikz[baseline=(char.base)]{            \node[shape=circle,fill,inner sep=1pt] (char) {\textcolor{white}{#1}};}}
\definecolor{ourblue}{HTML}{1A56DB}
\title{\name: Democratizing Large-Scale 3DGS Training via \\ Locality-Diversity Aware Image Reordering and Attribute-wise Sparse Adam}
\author{
    Dawoon Jeong\textsuperscript{\rm 1},
    Donghyun Lee\textsuperscript{\rm 1},
    Soonho Kim\textsuperscript{\rm 1},
    Jaesik Park\textsuperscript{\rm 1},
    Jae W. Lee\textsuperscript{\rm 1},
    Hongil Yoon\textsuperscript{\rm 1,2}
}
\affiliations{
    \textsuperscript{\rm 1}Seoul National University\\
    \textsuperscript{\rm 2}Google\\
    \{daun20211, eudh1206, rlatnsgh0708, jaesik.park, jaewlee\}@snu.ac.kr, hongilyoon@google.com
}

\begin{document}

\maketitle

\begin{abstract}
Although 3D Gaussian Splatting (3DGS) has achieved remarkable success in novel view synthesis, training on large-scale scenes remains challenging due to high GPU memory demands that often exceed single consumer-grade GPU memory. While CPU offloading mitigates this limit, existing systems suffer from severe training slowdowns driven by CPU–GPU communication and CPU optimizer updates. To eliminate these bottlenecks, we present \name, a framework built on a frugal design principle: directly reducing redundant CPU–GPU communication and unnecessary CPU optimizer work rather than merely hiding overheads via execution overlap. This makes \name orthogonal and complementary to existing overlap-based offloading systems. Specifically, \name introduces: (1) Locality-Diversity-Aware Image Reordering, which maximizes Gaussian reuse across views to cut the CPU-GPU communication costs, and (2) Attribute-wise Sparse Adam, which selectively applies sparse updates for opacity and spherical harmonics coefficients to reduce the CPU optimizer computations. Across six large-scale scenes, \name achieves geometric mean speedups of 1.57$\times$ over CLM and 1.26$\times$ over GS-Scale while preserving rendering quality.

\end{abstract}

\section{Introduction}
3D Gaussian Splatting (3DGS)~\cite{3dgs} has emerged as a leading approach to novel-view synthesis, combining high visual quality with real-time rendering by representing a scene as a set of trainable 3D Gaussian primitives. However, training 3DGS on large-scale scenes still remains a challenge due to its significant GPU memory usage. Reconstructing such scenes often demands tens of millions of Gaussians~\cite{citygaussian,vastgaussian}, quickly exceeding the memory capacity of a single consumer-grade GPU. While distributed training~\cite{grendel,dogs,splaxel,gaian,retinags} provides the necessary memory, its hardware cost makes this approach impractical for individual creators and small-scale professionals~\cite{volinga,apopei,supersplat,polycam}. Thus, enabling large-scale 3DGS training on a single consumer-grade GPU is critical for accessibility.

\begin{figure}[t]
    \centering
    \includegraphics[width=\linewidth]{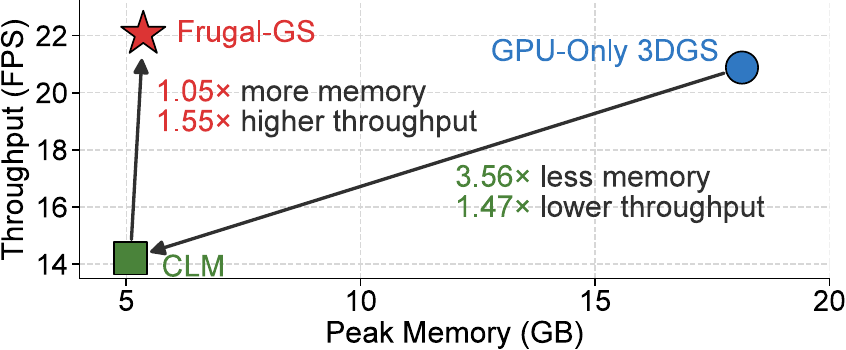}
    \caption{Peak GPU memory and training throughput on SZIIT, with comparable rendering quality across methods.}
    \label{fig:memory_speed_teaser}
\end{figure}

CPU offloading based solutions such as GS-Scale~\cite{gsscale} and CLM~\cite{clm} address this memory bottleneck by offloading Gaussian parameters and optimizer states to CPU memory. However, these approaches significantly slow down the training process, due to substantial overheads of CPU-GPU communication and CPU-side optimizer updates. Although these works attempt to hide these overheads by overlapping them with GPU computation, the latency cannot be fully masked, ultimately bottlenecking training throughput.

We present \textbf{\name}, which embodies a frugal design principle:
reducing redundant CPU-GPU communication and unnecessary CPU
optimizer work rather than merely hiding these overheads through
execution overlap. \emph{This makes \name orthogonal and complementary
to overlap-based existing CPU-offloading systems.} Specifically, \name introduces two core techniques:
\begin{itemize}
    \item \textbf{Locality-Diversity Aware Image Reordering (LDR):} Reduces CPU-GPU communication by reordering images to maximize Gaussian reuse across consecutive views while preserving viewpoint diversity to prevent quality loss.
    \item \textbf{Attribute-wise Sparse Adam (ASA):} Selectively updates opacity and spherical harmonics coefficients only for visible Gaussians while retaining dense updates for geometric attributes, significantly reducing CPU optimizer work while improving rendering quality.
\end{itemize}

As shown in Figure~\ref{fig:memory_speed_teaser}, \name recovers the throughput lost by CPU offloading while retaining its low memory footprint. Across six large-scale scenes, \name achieves a geomean throughput speedup of 1.57$\times$ over CLM and 1.26$\times$ over GS-Scale, all without sacrificing rendering quality.


\section{Background and Related Work}

\subsection{3DGS Training and Its Scaling Challenge}
\paragraph{3DGS Training}
3D Gaussian Splatting (3DGS) represents a 3D scene using explicit Gaussian primitives~\cite{3dgs}. Each Gaussian is parameterized by a 3D mean, scale, rotation, opacity, and spherical harmonics (SH) coefficients for view-dependent color. Starting from a sparse point cloud obtained by SfM~\cite{colmap}, 3DGS optimizes these attributes so that rendered images match the training images captured from various camera viewpoints.

At each iteration, 3DGS samples a training view and renders the scene through differentiable Gaussian rasterization. Gaussians visible from the current camera are projected onto the image plane and the colors of projected Gaussians are blended in depth order to produce the image. The rendered image is then compared with the corresponding ground-truth image using a photometric reconstruction loss, and gradients are backpropagated to update the Gaussian attributes, typically with the Adam~\cite{adam} optimizer.

\paragraph{Challenges of Scaling in 3DGS Training}
Reconstructing large-scale scenes requires scaling to a larger number of Gaussians to represent complex geometry and view-dependent appearance.
Under a limited Gaussian budget, complex regions are underrepresented, causing severe reconstruction degradation.

However, scaling the number of Gaussians directly increases the memory footprint of training. Conventional GPU-only 3DGS training keeps Gaussian parameters, gradients, and optimizer states resident in GPU memory throughout training. Since all of these components grow with the number of Gaussians, large-scale scenes can quickly exceed the memory capacity of a single consumer-grade GPU.

This memory bottleneck creates a fundamental barrier to democratizing large-scale 3DGS. 
In practice, GPU-only training either fails due to out-of-memory errors or requires restricting the model size, forcing users to rely on expensive multi-GPU servers or datacenter-scale resources. 
Scaling 3DGS within single-GPU memory constraints is therefore essential for democratizing large-scale 3DGS training.

\subsection{CPU Offloading-based 3DGS Training}
\begin{figure}[t]
    \centering
    \includegraphics[width=0.95\linewidth]{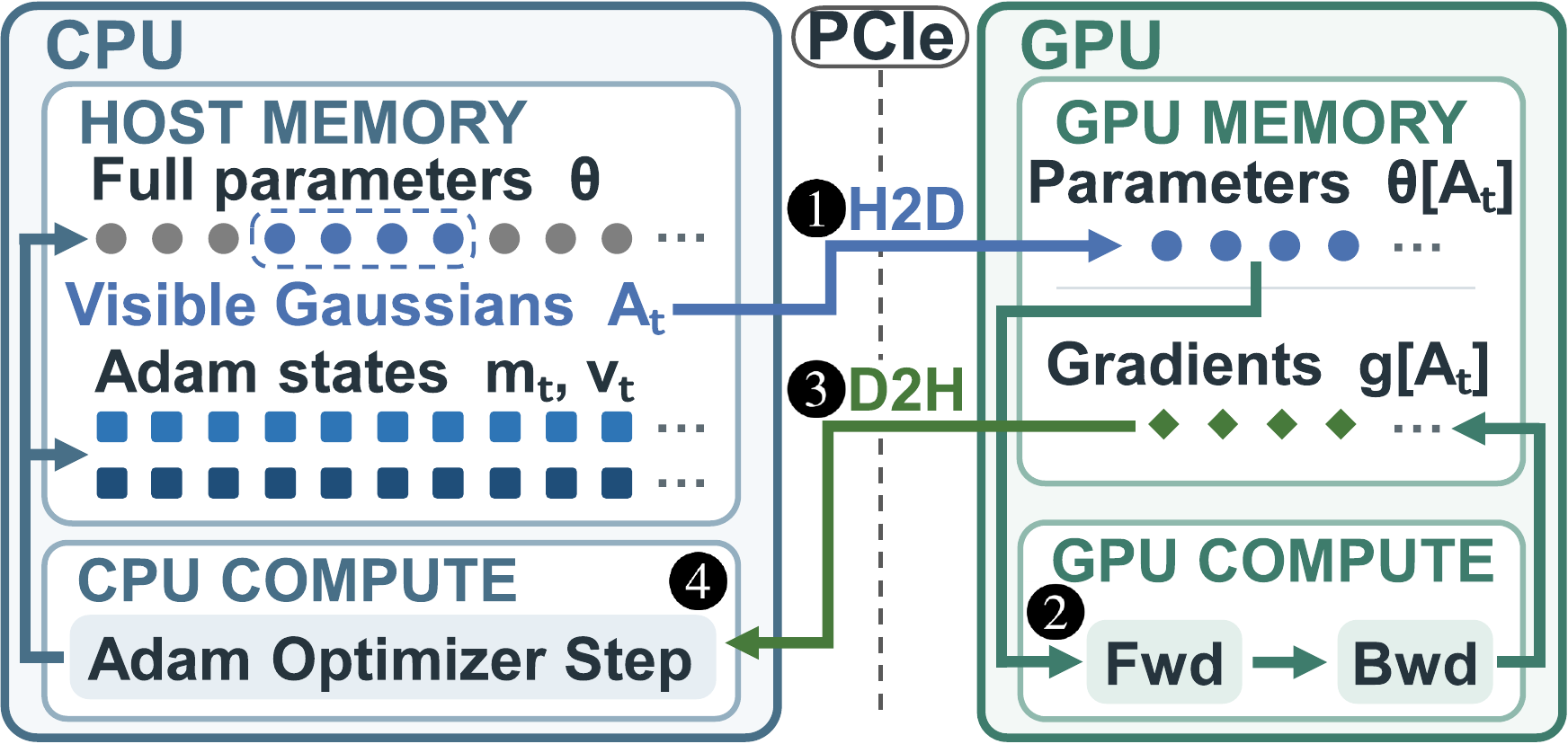}
    \caption{Overview of CPU offloading-based 3DGS training.}
    \label{fig:cpu_offloaded_training}
\end{figure}

CPU offloading, previously used to reduce GPU memory demands in large-model training\mbox{~\cite{zerooffload}}, has recently emerged as an active area of research for scaling 3DGS training~\cite{gsscale, clm, tidegs, lodofgaussians}. These methods alleviate the GPU memory capacity bottleneck by keeping all Gaussian parameters and optimizer states in CPU memory. Figure~\ref{fig:cpu_offloaded_training} demonstrates the CPU offloading-based 3DGS training process. 
During training, the system \circled{1} transfers the parameters of visible Gaussians for the current viewpoint to GPU memory, \circled{2} performs the forward and backward passes on the GPU, \circled{3} sends the resulting gradients back to CPU memory, and \circled{4} runs the optimizer update on the CPU using the transferred gradients and the optimizer states resident in CPU memory.
Because standard Adam updates all Gaussians, GPU optimization requires optimizer states for all Gaussians to reside in GPU memory, largely negating memory savings from offloading.

However, CPU offloading replaces a GPU memory capacity bottleneck with a severe training throughput bottleneck caused by CPU-GPU communication and CPU-side optimizer updates. Parameters and gradients transferred across CPU and GPU require nonnegligible amount of CPU-GPU communication times, while optimizer updates performed on the CPU also incur significant training slowdown due to CPU's limited memory bandwidth. Although previous works have tried to hide these overheads by overlapping them with GPU computations (i.e., forward and backward passes), the overlap is usually insufficient. As a result, the remaining CPU work and transfer latency fall on the critical path, which stalls the GPU and ultimately reduces end-to-end training throughput. We analyze these bottlenecks in detail in Section~\ref{sec:challenges}.

\subsection{Related Work}
\label{sec:related_works}

\paragraph{Multi-GPU Training-based Approach}
Grendel~\cite{grendel} scales 3DGS training via distributed training across multiple GPUs by using sparse communication and load balancing to exchange only the Gaussians needed by each partition. While the approach increases aggregate GPU memory and compute capability, it causes significant inter-GPU communication overhead that degrades overall training efficiency. Furthermore, such distributed approaches are highly resource-intensive, making them impractical for individual users who lack access to multi-GPU environments.

\paragraph{CPU Offloading-based Approach}
GS-Scale~\cite{gsscale} and CLM~\cite{clm} are the first to propose CPU offloading-based 3DGS training systems. GS-Scale mainly targets the conventional single-batch setting and reduces CPU optimizer update overhead with CPU-GPU overlapped execution and deferred optimizer updates. CLM extends CPU offloading-based 3DGS training to a multi-batch setting. 
CLM processes images sequentially within each batch and applies one optimizer update afterward, avoiding batch size proportional GPU memory growth. It further overlaps CPU-GPU communication and CPU updates with GPU computation to reduce offloading overhead.
A LoD of Gaussians~\cite{lodofgaussians} employs out-of-core offloading combined with a hierarchical Level-of-Detail (LoD) to manage large-scale scenes. TideGS~\cite{tidegs} expands the scope of offloading from the CPU to the SSD level, streaming Gaussian data directly from storage.

Importantly, \name is orthogonal and complementary to these systems. Whereas existing techniques focus on hiding latency via compute-transfer overlapping, \emph{\name algorithmically reduces the absolute transfer and computation volume, providing synergistic speedups when combined with existing offloading frameworks.}
\section{Challenges in CPU Offloading}
\label{sec:challenges}

\subsection{Empirical Bottleneck Analysis}


\begin{figure}[t]
\centering
\includegraphics[width=\linewidth]{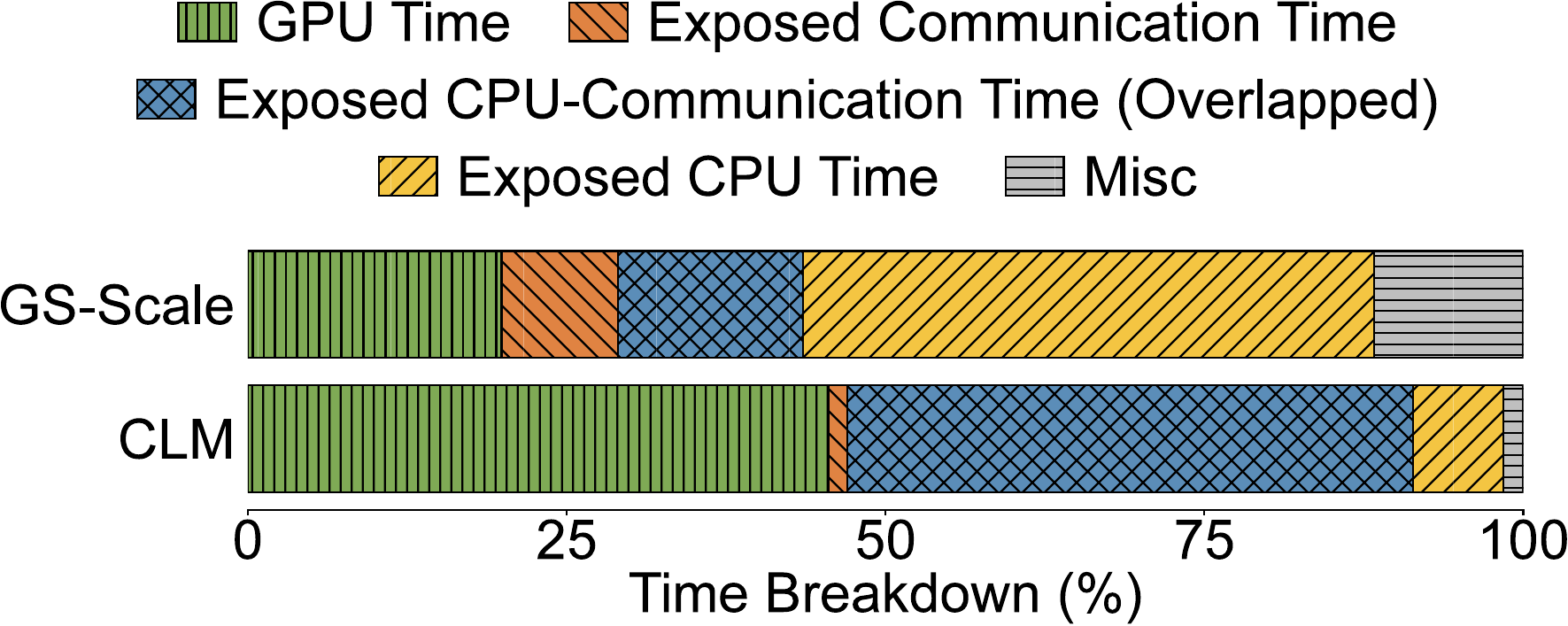}
\caption{Training-time breakdown of GS-Scale and CLM on LFLS. All exposed CPU and communication times represent portions that do not overlap with GPU time. GS-Scale and CLM use batch sizes of 1 and 8, respectively.}
\label{fig:offloading-overhead}
\end{figure}

We analyze the bottlenecks in existing CPU offloading-based 3DGS training systems (GS-Scale and CLM) by profiling step-time on the LFLS scene from the GauU-Scene~\cite{gauuscene} dataset. Figure~\ref{fig:offloading-overhead} shows that GPU time (i.e., forward \& backward) accounts for only 19.9\% of the step time in GS-Scale and 45.6\% in CLM. Over half of the training time is consumed by CPU optimizer updates and CPU-GPU communication, identifying them as the primary bottlenecks in SOTA CPU offloading-based systems.

The composition of the exposed overhead differs between the two systems. The CPU optimizer updates account for 44.8\% of the step time in GS-Scale but only 7.1\% in CLM. This disparity stems from optimizer update frequency. Since GS-Scale targets single-batch training, it performs an optimizer update after every iteration, while CLM targets multi-batch training with a batch size of \(N\), amortizing the update cost across \(N\) forward/backward passes.

The exposed times in Figure\mbox{~\ref{fig:offloading-overhead}} are measured relative to GPU execution. CPU optimizer updates and CPU--GPU transfers can also overlap with each other and may contend for shared host-side resources while running concurrently. Reducing either workload can shorten both its non-overlapping portion and the interval in which the two operations overlap. On LFLS, their overlap decreases from 273.9 ms/batch in CLM to 179.3 with LDR, 171.4 with ASA, and 81.3 with both.

The substantial overhead in both systems motivates the key principle of \name: rather than relying solely on overlap scheduling, we explicitly reduce CPU optimizer work and CPU-GPU communication. Thus, \name minimizes GPU stalls and achieves near ideal pipeline while preserving rendering quality.




\subsection{Challenge 1: CPU Optimizer Update}
Two main factors cause the CPU-side optimizer bottleneck in 3DGS training. First, unlike forward and backward passes, the optimizer must update all Gaussians, not just visible ones, because momentum-based optimizers like Adam (standardly used in 3DGS) retain non-zero states for invisible Gaussians in a given training iteration. Hence the update overhead scales with the total Gaussian count rather than the visible subset. Second, Adam is memory-bandwidth-bound, repeatedly reading and writing parameters, gradients, and optimizer states while performing relatively little computation. While a high-end desktop with DDR5 CPU memory peaks at roughly 89.6 GB/s~\cite{intel13900k}, an NVIDIA RTX 4090 provides 1.01 TB/s~\cite{nvidiaada}. This massive $11\times$ bandwidth disparity makes CPU-side processing highly inefficient. Consequently, CPU optimizer latency typically exceeds GPU execution time, preventing this overhead from being hidden behind GPU operations (Figure~\ref{fig:offloading-overhead}).

\begin{figure}[t]
    \centering
    \begin{tabular}{@{}c@{\hspace{0.02\columnwidth}}c@{}}
        \includegraphics[width=0.260\columnwidth]{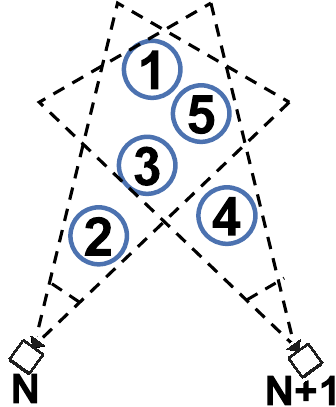} &
        \includegraphics[width=0.717\columnwidth]{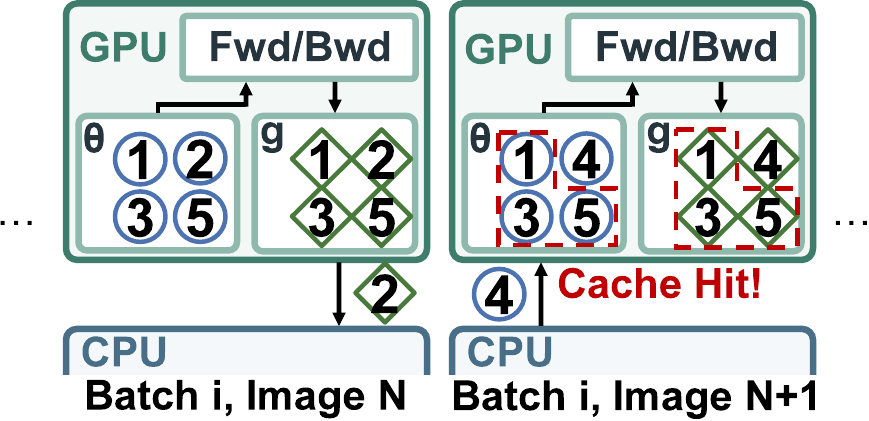} \\
        {\small (a)} & {\small (b)}
    \end{tabular}
    \caption{Illustration of Gaussian reuse across consecutive images during multi-batch 3DGS training. (a) Gaussian visibility across consecutive viewpoints. (b) Parameter reuse and gradient accumulation through GPU caching.}
    \label{fig:gaussian-reuse}
\end{figure}

\subsection{Challenge 2: CPU-GPU Communication}
\label{sec:challenge2}

Figure~\ref{fig:gaussian-reuse} illustrates the CPU-GPU communication pattern during multi-batch training, where multiple images are processed per optimizer update (i.e., batch size \(>1\)). As explained in Section~\ref{sec:related_works}, the images within each batch are processed sequentially, with their gradients accumulated before a single optimizer update, to limit GPU memory usage. Assume that two consecutive training images in the same batch (i.e., image $N$ and $N+1$) have three shared Gaussians (i.e., Gaussian 1, 3, 5) in their viewing frustum (Figure~\ref{fig:gaussian-reuse}(a)). Their parameters and gradients are cached to the GPU, avoiding redundant CPU-GPU communication (Figure~\ref{fig:gaussian-reuse}(b)). The cached parameters (i.e., \(\theta_1\), \(\theta_3\), \(\theta_5\)) are reused and the cached gradients (i.e., \(g_1\), \(g_3\), \(g_5\)) are accumulated on GPU when processing image \(N+1\), requiring data transfer only for unshared Gaussians (i.e., \(g_2\) and \(\theta_4\)).

Consequently, CPU-GPU communication volume heavily depends on the Gaussian overlap between consecutive images. Unfortunately, conventional 3DGS training systems do not consider this transfer pattern and train on randomly shuffled images. Thus, the Gaussian overlap between the training images is low, especially in large-scale scenes where different viewpoints observe substantially different regions.

\begin{figure}[t]
    \centering
    \includegraphics[width=0.94\linewidth]{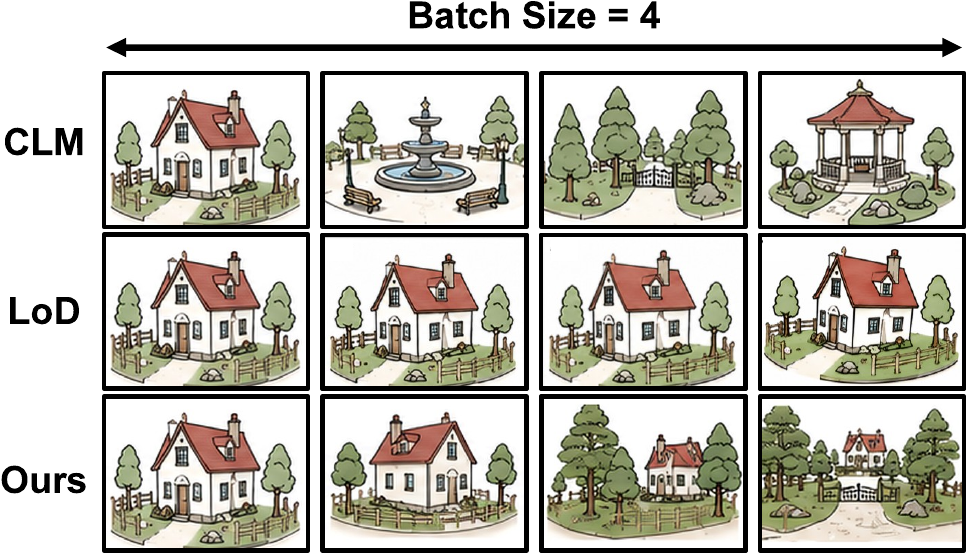}
    \caption{Comparison of training image ordering policies for improving CPU-GPU communication. The scene images are AI-generated illustrations used solely for visualization.}
    \label{fig:reordering_comparison}
\end{figure}

Several existing approaches attempt to improve Gaussian reuse across images via image reordering, but each has its own limitation as demonstrated in Figure~\ref{fig:reordering_comparison}. For instance, CLM reorders training images within each batch so that the Gaussian overlap is maximized. While this intra-batch reordering completely preserves rendering quality, its batch-local scope restricts broader reuse across the entire training sequence. In contrast, A LoD of Gaussians addresses this at a global scale by selecting nearby training views. While this maximizes Gaussian reuse, repeatedly choosing spatial neighbors makes consecutive training views highly correlated, resulting in reduced training-view diversity and significant rendering quality loss as we show in Section~\ref{sec:eval-related-works}. Consequently, none of the existing approaches have proposed a reordering strategy that maximizes Gaussian reuse without compromising rendering quality, which motivates us to design a new reordering strategy that achieves both. 


\section{\name  Design}
\subsection{Locality-Diversity Aware Image Reordering}

\begin{figure}[t]
    \centering
    \includegraphics[width=0.94\linewidth]{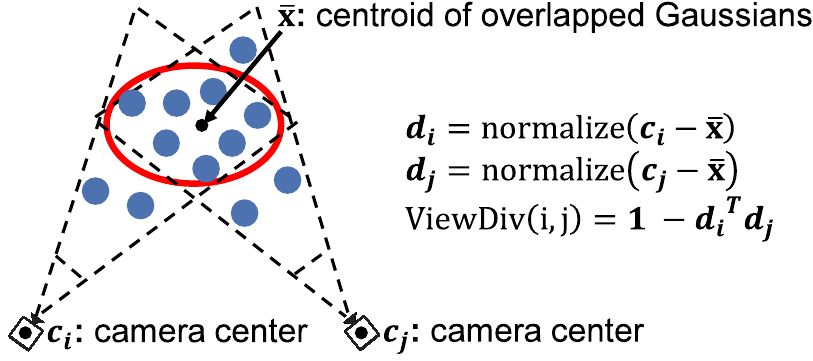}
    \caption{Computation of viewpoint diversity based on each mutually visible Gaussian and the camera centers.}
    \label{fig:ViewDiv}
\end{figure}

\begin{algorithm}[tb]
\caption{Locality-Diversity Aware Image Reordering}
\label{alg:ir}
\begin{algorithmic}[1]
\STATE \textbf{Input:} Training image indices $I$
\STATE \textbf{Output:} Reordered training image indices $O$
\STATE \textbf{Parameter:} Window size $W$, Viewpoint threshold $\tau$

\STATE \textbf{Greedy order construction}
\STATE $O \leftarrow [\mathrm{Seed}]$
\STATE $\mathrm{candidates} \leftarrow \texttt{Remove}(I, \mathrm{Seed})$

\WHILE{$\mathrm{candidates}$ is not empty}
    \STATE $\mathrm{recent\_window} \leftarrow O[-W:]$
    \STATE $\mathrm{pool} \leftarrow \mathrm{candidates}$

    \STATE \textit{// Exclude candidates with low viewpoint diversity}
    \renewcommand{\algorithmicdo}{\textbf{do} \hspace{2mm}\textit{// Recent image index}}
    \FOR{$i \in \mathrm{recent\_window}$}
        \renewcommand{\algorithmicdo}{\textbf{do} \hspace{2mm}\textit{// Candidate image index}}
        \FOR{$j \in \mathrm{pool}$}
            \renewcommand{\algorithmicdo}{\textbf{do}}
            \STATE $\mathrm{div} \leftarrow \texttt{ViewDiv}(i,j)$ \hspace{2mm}\textit{// Figure 6}
            \IF{$\mathrm{div} < \tau$}
                \STATE $\mathrm{pool} \leftarrow \texttt{Remove}(\mathrm{pool}, j)$
            \ENDIF
        \ENDFOR
    \ENDFOR

    \STATE \textit{// Select the next view}
    \IF{$\mathrm{pool}=\emptyset$}
        \STATE $j^\star \leftarrow \texttt{RandomChoice}(\mathrm{candidates})$
    \ELSE
        \STATE $j^\star \leftarrow \texttt{MaxGaussianOverlap}(\mathrm{pool},O[-1])$
    \ENDIF
    \STATE $O \leftarrow \texttt{Append}(O,j^\star)$
    \STATE $\mathrm{candidates} \leftarrow \texttt{Remove}(\mathrm{candidates}, j^\star)$
\ENDWHILE

\RETURN $O$

\end{algorithmic}
\end{algorithm}

\begin{table}[t]
\centering
\normalsize
\setlength{\tabcolsep}{2.5pt}
\begin{tabular}{l|c|c|c}
\textbf{Reordering Scheme} & \textbf{PSNR $\uparrow$} & \textbf{SSIM $\uparrow$} & \textbf{LPIPS $\downarrow$} \\
\hline
\hline
Baseline (No Reordering) & 24.54 & 0.771 & 0.171 \\
Maximize Overlap Only & 24.02 & 0.756 & 0.190 \\
+ Previous Image ($W=1$) & 24.12 & 0.762 & 0.181 \\
+ Recent Window ($W=15$) & 24.50 & 0.771 & 0.171 \\
\hline
\end{tabular}
\caption{Ablation study of the Locality-Diversity Aware Image Reordering on the LFLS dataset.}
\label{tab:ir_ablation}
\end{table}

Maximizing locality between consecutive training images effectively reduces CPU-GPU communication. However, naively maximizing Gaussian overlap degrades training accuracy. Images with high Gaussian overlap are typically captured from nearby viewpoints. Selecting them repeatedly updates the same Gaussians from nearly identical viewing directions. These redundant observations lead to highly correlated gradients lacking the geometric diversity required to accurately learn depth, visibility, opacity, and occlusion relationships, significantly dropping rendering quality (Table~\ref{tab:ir_ablation}).

To address this, we propose \textit{Locality-Diversity Aware Image Reordering} that balances (1) Gaussian reuse and (2) viewpoint diversity. 
We define viewpoint diversity between an image pair $i$ and $j$ based on the cosine similarity of their viewing directions relative to mutually visible Gaussians in both images, since only these commonly visible Gaussians cause gradient redundancy. We first identify the subset of mutually visible Gaussians as shown in Figure~\ref{fig:ViewDiv}. Then we represent this shared region by its spatial centroid $\bar{\mathbf{x}}$. Using the camera centers $c_i$ and $c_j$ of the two images, we compute the normalized viewing direction vectors $d_i$ and $d_j$ pointing from the centroid $\bar{\mathbf{x}}$ to each camera center. Finally, the viewpoint diversity is calculated as one minus the cosine similarity between these two direction vectors, i.e., $1-\mathbf{d}_i^\top\mathbf{d}_j$.

Using this diversity metric, a simple approach would be to select the image with the highest Gaussian overlap among the candidates whose viewpoint diversity with the previous image is sufficiently high. However, we observe that checking only the single previous image is insufficient. The selected image's viewpoint might differ from the previous image but may still share very similar viewpoints with other recently processed images. This still causes repeated updates from similar directions over a short interval, degrading rendering quality as shown in Table~\ref{tab:ir_ablation}.

Thus, we apply the viewpoint diversity constraint over a window of recently selected images, not just a single previous image. Algorithm~\ref{alg:ir} shows the overall flow of our reordering strategy. The process begins by initializing the reordered list $O$ with a seed image and setting the remaining images as the candidate pool (line 5-6). At each iteration, we define a sliding window of size $W$ that contains the recently selected images (line 8). If a candidate's diversity with any image in the window falls below the threshold $\tau$, it is excluded from the candidate pool (line 11-18). Finally, among the remaining candidates, we select the image $j^\star$ that exhibits the maximum Gaussian overlap with the previous image (line 23). If filtering leaves no eligible candidate, we select a random unvisited view. This image is appended to the output list $O$ and removed from the global candidate pool (lines 25--26). The entire process is repeated until all training images have been scheduled. Appendix\mbox{~\ref{app:ldr_algorithm_details}} describes visibility estimation, overlap filtering, and training schedule construction. We set $W$=15 and $\tau$=0.1 for all experiments, with their sensitivity analyzed in Section~\ref{sec:sensitivity}.

Table~\ref{tab:ir_ablation} demonstrates our ablation study results. Reconstruction quality drops significantly without the viewpoint-diversity constraint. While checking only the single previous image improves performance, it still suffers from non-negligible rendering quality degradation. Enforcing viewpoint diversity over a recent window achieves reconstruction quality highly comparable to the baseline without reordering.

\subsection{Attribute-wise Sparse Adam}

\begin{table}[t]
\centering
\normalsize
\setlength{\tabcolsep}{6pt}
\begin{tabular}{c|c|c|c}
\textbf{Optimizer} & \textbf{PSNR $\uparrow$} & \textbf{SSIM $\uparrow$} & \textbf{LPIPS $\downarrow$} \\
\hline
\hline
Adam & 24.30 & 0.761 & 0.174 \\
Sparse Adam & 24.17 & 0.747 & 0.212 \\
ASA & 24.55 & 0.767 & 0.170 \\
\hline
\end{tabular}
\caption{Comparison among Adam, Sparse Adam, and Attribute-wise Sparse Adam (ASA) optimizers on the LFLS dataset on the GS-Scale backend.}
\label{tab:adam_comparison}
\end{table}

\begin{figure}[t]
    \centering
    \includegraphics[width=0.9\linewidth]{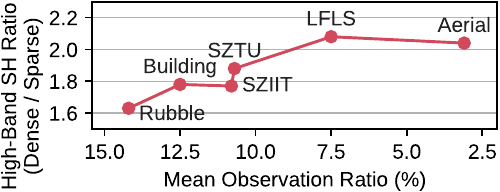}
    \caption{
    Dense-to-Sparse ratio of the median per-Gaussian high-band SH energy, computed over the final Gaussians in each scene. Scenes are ordered by mean observation ratio.
    }
    \label{fig:sh_sparsity}
\end{figure}



A critical bottleneck in CPU-side optimizer update is that the Adam optimizer's momentum terms require updating all Gaussians, regardless of visibility. Deploying Sparse Adam~\cite{taming3dgs,gsplat} to skip updates for zero-gradient (i.e., invisible) Gaussians could be a simple and reasonable solution, but we observe that applying it across all attributes severely degrades rendering quality as shown in Table~\ref{tab:adam_comparison}. To resolve this issue, we propose the Attribute-wise Sparse Adam (ASA) optimizer.

In the ASA optimizer, geometric parameters (i.e., mean, scale, and quaternion) are optimized with Dense Adam, while opacity and spherical harmonics (SH) coefficients are optimized with Sparse Adam. Since mean, scale, and quaternion determine each Gaussian's position, spatial extent, and orientation, sparsifying their updates can hinder geometry optimization and degrade reconstruction quality. To isolate the effect of sparse geometric updates, we start from ASA on Rubble with GS-Scale and sparsify one geometric attribute at a time. Opacity and SH remain sparse, and the two other geometric attributes remain dense. Each variant degrades rendering quality, with PSNR drops of 0.97--1.14\mbox{\,}dB relative to ASA (Table\mbox{~\ref{tab:geometry-ablation}}). These results support retaining dense updates for mean, scale, and quaternion. In contrast, opacity and SH coefficients are better suited for Sparse Adam for the reasons outlined below.

\begin{table}[t]
\centering
\normalsize
\setlength{\tabcolsep}{5pt}
\renewcommand{\arraystretch}{1.05}
\begin{tabular}{c|c|c|c}
\textbf{Sparse geometry} & \textbf{PSNR $\uparrow$} & \textbf{SSIM $\uparrow$} & \textbf{LPIPS $\downarrow$} \\
\hline
\hline
None (ASA) & 26.36 & 0.809 & 0.147 \\
Mean & 25.31 & 0.768 & 0.195 \\
Scale & 25.22 & 0.763 & 0.209 \\
Quaternion & 25.39 & 0.770 & 0.190 \\
\hline
\end{tabular}
\caption{Geometric attribute ablation on Rubble with GS-Scale. Opacity and SH use sparse updates in all variants.}
\label{tab:geometry-ablation}
\end{table}

On Aerial with GS-Scale, we keep geometry dense and independently vary whether opacity and SH use sparse updates. Each change alone improves rendering quality relative to fully dense Adam. Combining them as in ASA raises PSNR from 27.73 to 28.35\mbox{\,}dB and achieves the best SSIM and LPIPS among the four variants (Table\mbox{~\ref{tab:appearance-ablation}}). The individual and combined results support using sparse updates for both opacity and SH.

\begin{table}[t]
\centering
\normalsize
\setlength{\tabcolsep}{5pt}
\renewcommand{\arraystretch}{1.05}
\begin{tabular}{c|c|c|c}
\textbf{Sparse Attributes}
& \textbf{PSNR$\uparrow$}
& \textbf{SSIM$\uparrow$}
& \textbf{LPIPS$\downarrow$} \\
\hline
\hline
None & 27.73 & 0.876 & 0.082 \\
Opacity & 28.01 & 0.887 & 0.074 \\
SH & 28.21 & 0.884 & 0.076 \\
Opacity + SH & 28.35 & 0.890 & 0.072 \\
\hline
\end{tabular}
\caption{
Opacity and SH ablation on Aerial with GS-Scale. Only the listed attributes use Sparse Adam.
}
\label{tab:appearance-ablation}
\end{table}

First, opacity benefits from Sparse Adam because updating opacity only for Gaussians that are active in the current training step avoids unnecessary updates to inactive Gaussians. This prevents inactive Gaussians from being repeatedly suppressed, ensuring that they remain available for future views instead of becoming dead Gaussians. Experimental results in Appendix~\ref{sec:dead_gaussian} support our claim.

Second, Sparse Adam is also beneficial for SH coefficients, but for a different reason rooted in their view-dependent nature. Unlike opacity, SH coefficients encode how a Gaussian's color varies with viewing direction, so they are constrained only by the training views that actually observe the Gaussian. In large-scale scenes, a Gaussian is active in as low as $3\%$ in city-scale scenes. In Dense Adam, stale SH updates shrink during consecutive zero-gradient steps. Over \mbox{$k$} such steps, the second-moment estimate is scaled by \mbox{$\beta_2^k$}. When a Gaussian becomes visible again, Adam combines the squared new gradient with this decayed estimate. The resulting denominator is smaller than it would be with the retained history, so the same gradient makes a larger contribution to the update. Figure\mbox{~\ref{fig:sh_sparsity}} shows higher high-band SH energy under dense updates in sparsely observed scenes. Sparse Adam skips these updates and retains the second-moment estimate during inactivity, keeping SH coefficients consistent with the views that observe each Gaussian. This suppresses spurious view-dependent artifacts and preserves---and, in sparsely observed scenes, even improves---rendering quality, while reducing CPU-side optimizer work. Appendix\mbox{~\ref{sec:sh_inflation}} analyzes SH inflation and reports the LFLS optimizer controls (Table\mbox{~\ref{tab:supp-adam-controls}}).

By updating only visible Gaussians for opacity and SH coefficients, which together account for approximately 83\% (i.e., 49/59) of the total parameters, the ASA optimizer significantly reduces CPU-side optimizer overhead while improving the rendering quality (Table~\ref{tab:adam_comparison}).
\begin{figure*}[t]
    \centering
    \includegraphics[width=\textwidth]{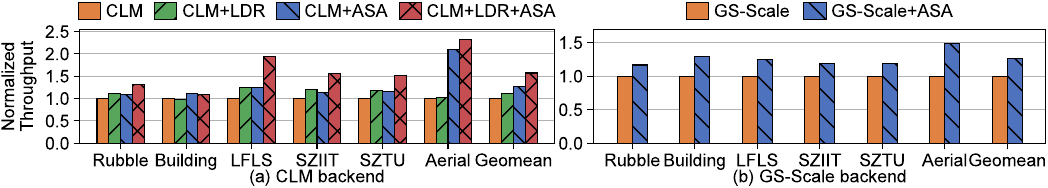}
    \caption{
    Training throughput of \name{} and its ablations on CLM and GS-Scale. Throughput is normalized to each baseline.
    }
    \label{fig:throughput_ablation}
\end{figure*}

\section{Evaluation}
\label{sec:evaluation}

\begin{table}[t]
\centering
\normalsize
\setlength{\tabcolsep}{4pt}
\begin{tabular}{c|c|c|c}
\textbf{Scene} & \textbf{Benchmark} & \textbf{Image Size} & \textbf{\#Gaussians} \\
\hline
\hline
Rubble   & Mill-19    & $1152 \times 864$  & $6$M  \\
Building & Mill-19    & $1152 \times 864$  & $8$M  \\
LFLS     & GauU-Scene & $1600 \times 1064$ & $16$M \\
SZIIT    & GauU-Scene & $1600 \times 1064$ & $13$M \\
SZTU     & GauU-Scene & $1600 \times 1064$ & $16$M \\
Aerial   & MatrixCity & $1600 \times 900$  & $40$M \\
\hline
\end{tabular}
\caption{
Evaluation scenes used in our experiments.}
\label{table:benchmark_scenes}
\end{table}

\subsection{Methodology}
\label{sec:eval-methodology}

\begin{table}[t]
\centering
\normalsize
\setlength{\tabcolsep}{4pt}
\begin{tabular}{@{}c|l|c|c|c@{}}
\textbf{Scene} & \textbf{Method}
& \textbf{PSNR$\uparrow$}
& \textbf{SSIM$\uparrow$}
& \textbf{LPIPS$\downarrow$} \\
\hline
\hline
\multirow{4}{*}{Rubble}
 & CLM      & 26.44 & 0.809 & 0.146 \\
 & +LDR     & 26.34 & 0.808 & 0.147 \\
 & +ASA     & 26.45 & 0.810 & 0.146 \\
 & +LDR+ASA & 26.24 & 0.809 & 0.146 \\
\hline
\multirow{4}{*}{Building}
 & CLM      & 22.69 & 0.791 & 0.145 \\
 & +LDR     & 22.63 & 0.789 & 0.145 \\
 & +ASA     & 22.64 & 0.793 & 0.143 \\
 & +LDR+ASA & 22.67 & 0.791 & 0.143 \\
\hline
\multirow{4}{*}{LFLS}
 & CLM      & 24.45 & 0.768 & 0.173 \\
 & +LDR     & 24.36 & 0.766 & 0.176 \\
 & +ASA     & 24.53 & 0.771 & 0.171 \\
 & +LDR+ASA & 24.50 & 0.771 & 0.171 \\
\hline
\multirow{4}{*}{SZIIT}
 & CLM      & 26.85 & 0.817 & 0.137 \\
 & +LDR     & 26.60 & 0.814 & 0.140 \\
 & +ASA     & 26.94 & 0.819 & 0.136 \\
 & +LDR+ASA & 26.77 & 0.818 & 0.137 \\
\hline
\multirow{4}{*}{SZTU}
 & CLM      & 25.48 & 0.852 & 0.100 \\
 & +LDR     & 25.42 & 0.850 & 0.101 \\
 & +ASA     & 25.55 & 0.854 & 0.099 \\
 & +LDR+ASA & 25.52 & 0.854 & 0.100 \\
\hline
\multirow{4}{*}{Aerial}
 & CLM      & 27.95 & 0.878 & 0.081 \\
 & +LDR     & 27.90 & 0.877 & 0.083 \\
 & +ASA     & 28.28 & 0.886 & 0.073 \\
 & +LDR+ASA & 28.37 & 0.888 & 0.073 \\
\hline
\end{tabular}
\caption{
Rendering quality comparison of \name{} and its ablations on CLM. Results are averaged over three runs.
}
\label{tab:quality_ablation_clm}
\end{table}

\begin{table}[t]
\centering
\normalsize
\setlength{\tabcolsep}{4pt}
\begin{tabular}{@{}c|l|c|c|c@{}}
\textbf{Scene} & \textbf{Method}
& \textbf{PSNR$\uparrow$}
& \textbf{SSIM$\uparrow$}
& \textbf{LPIPS$\downarrow$} \\
\hline
\hline
\multirow{2}{*}{Rubble}
 & GS-Scale & 26.22 & 0.807 & 0.147 \\
 & +ASA     & 26.36 & 0.809 & 0.147 \\
\hline
\multirow{2}{*}{Building}
 & GS-Scale & 22.60 & 0.791 & 0.145 \\
 & +ASA     & 22.69 & 0.792 & 0.142 \\
\hline
\multirow{2}{*}{LFLS}
 & GS-Scale & 24.30 & 0.761 & 0.174 \\
 & +ASA     & 24.55 & 0.767 & 0.170 \\
\hline
\multirow{2}{*}{SZIIT}
 & GS-Scale & 26.64 & 0.809 & 0.140 \\
 & +ASA     & 26.87 & 0.816 & 0.137 \\
\hline
\multirow{2}{*}{SZTU}
 & GS-Scale & 25.35 & 0.847 & 0.102 \\
 & +ASA     & 25.58 & 0.852 & 0.101 \\
\hline
\multirow{2}{*}{Aerial}
 & GS-Scale & 27.73 & 0.876 & 0.082 \\
 & +ASA     & 28.35 & 0.890 & 0.072 \\
\hline
\end{tabular}
\caption{
Rendering quality comparison of \name and its ablations on GS-Scale. Results are averaged over three runs.
}
\label{tab:quality_ablation_gsscale}
\end{table}

We implement \name on top of the GS-Scale~\cite{gsscale} and CLM~\cite{clm} codebases using their default environments: CLM uses PyTorch~\cite{pytorch} 2.6.0 and CUDA 12.4, whereas GS-Scale uses PyTorch 2.2.0 and CUDA 12.1. All experiments are conducted on Ubuntu 24.04.4 LTS using a desktop equipped with an Intel Core i9-13900K CPU, an NVIDIA RTX 4090 GPU, and 64 GB of system memory.
We evaluate \name on the scenes listed in Table~\ref{table:benchmark_scenes}.
Following GS-Scale, we downsample Mill-19~\cite{mega-nerf} images by a factor of $4$ and GauU-Scene~\cite{gauuscene} and MatrixCity~\cite{matrixcity} images to a resolution of 1.6K.

We adopt 3DGS-MCMC~\cite{3dgsmcmc} to equalize the number of Gaussians, ensuring a fair comparison when evaluating rendering quality. All methods process 200K training-view presentations, with relocation ending after 25K. Following the standard evaluation protocol, rendering quality is evaluated by using Peak Signal-to-Noise Ratio (PSNR), Structural Similarity Index Measure (SSIM)~\cite{ssim}, and Learned Perceptual Image Patch Similarity (LPIPS)~\cite{lpips}; higher PSNR/SSIM and lower LPIPS indicate better quality. Peak GPU memory is measured via PyTorch CUDA memory management APIs. Details are given in Appendix~\ref{app:eval_settings}.



\subsection{Training Throughput with Ablation Study}
To demonstrate the effectiveness of \name, we apply LDR and ASA to CLM and ASA alone to GS-Scale, comparing each configuration with its respective vanilla baseline. Figure~\ref{fig:throughput_ablation} reports the training throughput normalized to the corresponding baselines. For all experiments, we follow the default batch size of each backend, using 8 for CLM and 1 for GS-Scale. We include LDR's one-time preprocessing cost in end-to-end training time. We further evaluate training throughput across different batch sizes in Appendix~\ref{sec:sensitivity_batch_size}.


On the CLM backend, applying LDR and ASA yields individual geomean speedups of $1.12{\times}$ and $1.27{\times}$. Together, \name achieves a speedup of $1.57{\times}$, demonstrating that it successfully mitigates complementary overheads. LDR improves Gaussian reuse and reduces CPU-GPU communication, while ASA reduces CPU optimizer update overhead. We also evaluate ASA on top of GS-Scale and achieve a $1.26{\times}$ geomean speedup, demonstrating its generalizability across different CPU offloading methods. Note that LDR is not applicable to single-batch systems such as GS-Scale because per-image optimizer updates invalidate cached Gaussian parameters and prevent their reuse across consecutive images.



ASA is particularly effective in large-scale scenes (i.e., Aerial), where only a small fraction of the total Gaussians are visible from each camera view. For example, ASA achieves the largest speedups of $2.09{\times}$ and $1.49{\times}$ over CLM and GS-Scale respectively on the Aerial scene, which is the largest scene among our benchmarks. These results highlight that selectively updating visible Gaussians becomes increasingly critical as the scene scale increases. Appendix\mbox{~\ref{sec:supp-hardware}} reports speedups under different GPU and host-memory configurations.


\begin{figure}[t]
    \centering
    \includegraphics[width=\columnwidth]{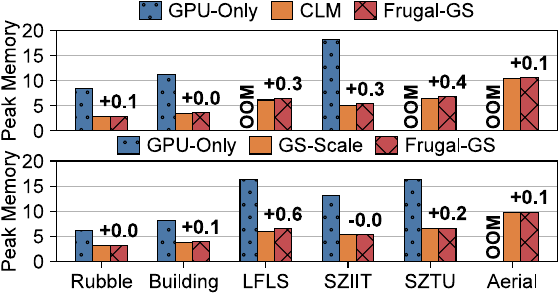}
    \caption{
    Peak GPU memory usage (in GB) of the baselines and \name. Values above the Frugal-GS bars denote changes in GB relative to the corresponding baselines.
    }
    \label{fig:peak_memory}
\end{figure}

\subsection{Impact on Rendering Quality with Ablation}

We evaluate the impact of \name on rendering quality in both CLM and GS-Scale. The reported results are averaged over three runs, with full mean and standard deviation statistics provided in Appendix~\ref{sec:full_quality}. To isolate the effect of each technique rather than model capacity, all configurations are evaluated under a fixed per-scene Gaussian budget. Table~\ref{tab:quality_ablation_clm} demonstrates that LDR has a negligible impact on rendering quality, confirming that our reordering strategy well preserves the viewpoint diversity while increasing the locality. On the other hand, ASA generally improves the rendering quality in both CLM and GS-Scale as shown in Tables~\ref{tab:quality_ablation_clm} and~\ref{tab:quality_ablation_gsscale}, indicating that selectively updating visible Gaussians for opacity and SH coefficients not only benefits training throughput, but also improves the overall optimization efficacy. Notably, this improvement is more pronounced in GS-Scale, which operates in a single-batch setting. This is because as the batch size increases, the proportion of updated Gaussians relative to the total Gaussians grows, thereby diminishing the advantage of updating only the visible ones. Consequently, \name matches or exceeds the baseline in rendering accuracy while maximizing training throughput. Appendix\mbox{~\ref{sec:supp-qualitative}} shows qualitative rendering comparisons.

\begin{table}[t]
\centering
\normalsize
\setlength{\tabcolsep}{2.5pt}
\begingroup
\small
\begin{tabular}{c|c|c|c|c|c|c|c}
\multicolumn{4}{c|}{\textbf{Window Size}}
& \multicolumn{4}{c}{\textbf{Viewpoint Threshold}} \\
\hline
\textbf{$W$}
& \textbf{PSNR$\uparrow$}
& \textbf{SSIM$\uparrow$}
& \textbf{LPIPS$\downarrow$}
& \textbf{$\tau$}
& \textbf{PSNR$\uparrow$}
& \textbf{SSIM$\uparrow$}
& \textbf{LPIPS$\downarrow$} \\
\hline
\hline
5
& 24.41 & 0.769 & 0.173
& 0.20
& 24.44 & 0.771 & 0.171 \\
10
& 24.50 & 0.771 & 0.171
& \textbf{0.10}
& 24.50 & 0.771 & 0.171 \\
\textbf{15}
& 24.50 & 0.771 & 0.171
& 0.05
& 24.43 & 0.770 & 0.173 \\
20
& 24.47 & 0.770 & 0.172
& 0.01
& 24.45 & 0.768 & 0.175 \\
\hline
\end{tabular}
\endgroup
\caption{
Sensitivity to LDR hyperparameters on CLM using the LFLS scene.
Each parameter is varied while the other is fixed to its selected value.
Selected values are shown in bold.
}
\label{table:ldr_hyperparameter_selection}
\end{table}

\subsection{Impact on GPU Peak Memory Usage}

Figure~\ref{fig:peak_memory} compares the peak memory usage of the baseline and \name. \name incurs only a marginal memory overhead, with a maximum increase of just $0.57$~GB and much smaller changes in most cases. These minor increases occur not because our technique introduces any inherent memory overhead, but because it slightly alters the final Gaussian distribution, increasing the maximum number of visible Gaussians from the most memory-intensive viewpoint. Overall, \name substantially improves throughput while preserving the memory savings of existing CPU-offloading systems.



\subsection{Sensitivity Study}
\label{sec:sensitivity}
We conduct a sensitivity study on hyperparameters used in LDR. Table~\ref{table:ldr_hyperparameter_selection} reports rendering quality with varying window sizes and viewpoint thresholds. Increasing the window size imposes a stricter constraint on image selection, which improves rendering quality until it saturates at \(W=15\). Similarly, a larger threshold imposes a stricter viewpoint-diversity constraint, with the highest PSNR observed at $\tau=0.1$. These findings justify our empirical choice of \(W=15\) and \(\tau=0.1\).

\begin{table}[t]
\centering
\normalsize
\setlength{\tabcolsep}{3pt}
\begin{tabular}{c|c|c|c|c|c}
\textbf{Scene} & \textbf{Method} & \textbf{Time}
& \textbf{PSNR$\uparrow$}
& \textbf{SSIM$\uparrow$}
& \textbf{LPIPS$\downarrow$} \\
\hline
\hline
\multirow{4}{*}{Rubble}
    & Baseline   & 8.35 & 26.56 & 0.809 & 0.146 \\
    & CLM        & 7.09 & 26.45 & 0.810 & 0.146 \\
    & LoD        & 7.99 & 25.45 & 0.791 & 0.159 \\
    & LDR (Ours) & 5.86 & 26.24 & 0.809 & 0.146 \\
\hline
\multirow{4}{*}{Building}
    & Baseline   & 9.94 & 22.80 & 0.795 & 0.141 \\
    & CLM        & 8.59 & 22.64 & 0.793 & 0.143 \\
    & LoD        & 8.86 & 22.37 & 0.780 & 0.155 \\
    & LDR (Ours) & 8.77 & 22.67 & 0.791 & 0.143 \\
\hline
\multirow{4}{*}{LFLS}
    & Baseline   & 13.36 & 24.54 & 0.771 & 0.171 \\
    & CLM        & 12.23 & 24.53 & 0.771 & 0.171 \\
    & LoD        & 12.99 & 24.06 & 0.747 & 0.196 \\
    & LDR (Ours) & 7.83  & 24.50 & 0.771 & 0.171 \\
\hline
\multirow{4}{*}{SZIIT}
    & Baseline   & 14.20 & 27.00 & 0.820 & 0.135 \\
    & CLM        & 12.43 & 26.94 & 0.819 & 0.136 \\
    & LoD        & 13.71 & 26.40 & 0.805 & 0.149 \\
    & LDR (Ours) & 9.15  & 26.77 & 0.818 & 0.137 \\
\hline
\multirow{4}{*}{SZTU}
    & Baseline   & 16.70 & 25.53 & 0.853 & 0.100 \\
    & CLM        & 14.84 & 25.55 & 0.854 & 0.099 \\
    & LoD        & 16.88 & 24.57 & 0.827 & 0.122 \\
    & LDR (Ours) & 11.30  & 25.52 & 0.854 & 0.100 \\
\hline
\multirow{4}{*}{Aerial}
    & Baseline   & 14.82 & 28.27 & 0.887 & 0.073 \\
    & CLM        & 13.88 & 28.28 & 0.886 & 0.073 \\
    & LoD        & 12.44 & 28.14 & 0.884 & 0.075 \\
    & LDR (Ours) & 12.51 & 28.37 & 0.888 & 0.073 \\
\hline
\end{tabular}
\caption{
Full comparison with other image reordering schemes. All experiments are performed on the CLM backend with ASA enabled. Baseline denotes the original training order without reordering. Training time is reported in \mbox{$10^3$} seconds.
}
\label{tab:reordering_comparison}
\end{table}

\subsection{Comparison with Related Work}
\label{sec:eval-related-works}

\paragraph{Reordering Schemes:}
We compare LDR with reordering schemes deployed in other CPU offloading-based 3DGS training systems (Table~\ref{tab:reordering_comparison}). First, we compare against CLM's intra-batch reordering. While CLM preserves the rendering quality by only changing the image order within the batch, it limits the range of reordering and fails to effectively reduce the CPU-GPU communication, resulting in much higher training time compared to LDR. Conversely, the reordering strategy deployed in A LoD of Gaussians selects nearby views based on camera proximity, causing severe rendering quality loss due to the lack of viewpoint diversity. LDR is the only method that shows significant training speedup while preserving rendering quality compared to baseline, substantiating our claim in Section~\ref{sec:challenge2}. LDR achieves geometric-mean speedups of $1.40\times$ over the baseline and $1.24\times$ over CLM while maintaining comparable rendering quality.


\paragraph{Sparse Optimizers:}
We compare ASA with AdamW-GS\mbox{~\cite{adamwgs}} on the same GS-Scale backend (Table\mbox{~\ref{tab:optimizer_comparison}}). AdamW-GS uses Re-State Regularization to reset optimizer states during densification and pruning, and Decoupled Attribute Regularization to apply attribute-specific weight decay. ASA gives higher PSNR and SSIM on five of the six scenes, with mixed LPIPS results. On Aerial, ASA improves all three metrics. ASA achieves these results with a simple attribute-wise update rule that keeps geometry updates dense and applies sparse updates to opacity and SH.

\begin{table}[t]
\centering
\normalsize
\setlength{\tabcolsep}{3.5pt}
\renewcommand{\arraystretch}{1.00}
\begin{tabular}{c|c|c|c|c}
\textbf{Scene} & \textbf{Method} & \textbf{PSNR$\uparrow$} & \textbf{SSIM$\uparrow$} & \textbf{LPIPS$\downarrow$} \\
\hline
\hline
\multirow{2}{*}{Rubble}
    & ASA (Ours) & 26.36 & 0.809 & 0.147 \\
    & AdamW-GS  & 26.16 & 0.807 & 0.145 \\
\hline
\multirow{2}{*}{Building}
    & ASA (Ours) & 22.69 & 0.792 & 0.142 \\
    & AdamW-GS  & 22.80 & 0.793 & 0.142 \\
\hline
\multirow{2}{*}{LFLS}
    & ASA (Ours) & 24.55 & 0.767 & 0.170 \\
    & AdamW-GS  & 24.45 & 0.765 & 0.170 \\
\hline
\multirow{2}{*}{SZIIT}
    & ASA (Ours) & 26.87 & 0.816 & 0.137 \\
    & AdamW-GS  & 26.74 & 0.813 & 0.134 \\
\hline
\multirow{2}{*}{SZTU}
    & ASA (Ours) & 25.58 & 0.852 & 0.101 \\
    & AdamW-GS  & 25.33 & 0.849 & 0.099 \\
\hline
\multirow{2}{*}{Aerial}
    & ASA (Ours) & 28.35 & 0.890 & 0.072 \\
    & AdamW-GS  & 27.76 & 0.876 & 0.081 \\
\hline
\end{tabular}
\caption{
Comparison with AdamW-GS. All methods are evaluated on the GS-Scale backend to ensure a fair comparison.
}
\label{tab:optimizer_comparison}
\end{table}



\section{Conclusion}
We present Frugal-GS, which accelerates CPU offloading-based 3DGS training systems by reducing the CPU-GPU communication and CPU optimizer overheads. LDR improves the Gaussian reuse across training views while preserving viewpoint diversity and ASA selectively applies sparse optimizer updates to opacity and SH coefficients while retaining dense updates for geometric attributes. Together, these techniques realize the frugal design of our
framework, yielding geomean throughput improvements of 1.57$\times$ and
1.26$\times$ over CLM and GS-Scale, respectively, while maintaining
comparable rendering quality.

\section*{Acknowledgments}
This work was supported by a National Research Foundation of Korea (NRF) grant (RS-2024-00405857) and an Institute of Information \& Communications Technology Planning \& Evaluation (IITP) grant (RS-2021-II211343: AI Graduate School Program at Seoul National University) funded by the Korea Government (MSIT). Additional support was provided by a research grant from Samsung Electronics and the Google Faculty Research Award. The source code is available at https://github.com/SNU-ARC/Frugal-GS.git. Jae W. Lee and Hongil Yoon are the corresponding authors.

\nocite{adamwgs}
\bibliography{aaai2027}

\clearpage
\appendix
\renewcommand{\thefigure}{S\arabic{figure}}
\renewcommand{\thetable}{S\arabic{table}}
\section*{Supplementary Material}

\setcounter{figure}{0}
\setcounter{table}{0}

\section{Extended Analysis}

\label{sec:supp-analysis}

In the main paper, we apply Sparse Adam to opacity and spherical harmonics (SH) coefficients while retaining Dense Adam for geometric attributes. This section analyzes the effects on these two attributes separately. We first characterize the inflation of high-order SH coefficients under sparse observations and then examine a distinct opacity-side failure mode.

\subsection{Sparse Adam for Spherical Harmonics}
\label{sec:sh_inflation}

To provide a densely observed reference outside our large-scale benchmarks, we additionally analyze the garden scene from Mip-NeRF 360~\cite{mipnerf360}. We use garden only for this diagnostic analysis and exclude it from all throughput and rendering-quality aggregates. In our measurement, each Gaussian in garden is observed in 45.2\% of the training frames, providing a reference at the dense end of the observation-sparsity spectrum.

\begin{figure}[t]
    \centering
    \includegraphics[width=0.9\linewidth]{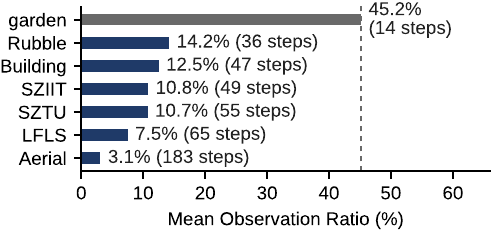}
    \caption{
    Mean observation ratio per Gaussian across scenes, with the
    99th-percentile length of consecutive unobserved steps in
    parentheses. Benchmark scenes are markedly sparser than the
    object-centric garden scene.
    }
    \label{fig:supp-sparsity}

    \medskip
    \includegraphics[width=0.9\linewidth]{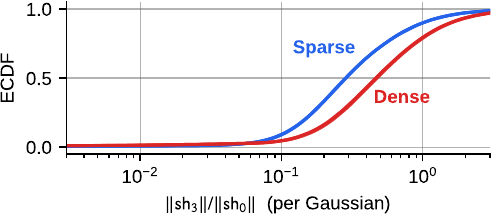}
    \caption{
    Empirical cumulative distribution (ECDF) of the per-Gaussian
    degree-3 SH energy ratio $\|sh_3\|/\|sh_0\|$ on Rubble over four
    seeds. Under Dense Adam, the entire distribution shifts toward
    larger values.
    }
    \label{fig:supp-bandwise}
\end{figure}

Figure~\ref{fig:supp-sparsity} reports the mean observation ratio per Gaussian for each scene, with the 99th-percentile length of consecutive unobserved steps in parentheses. In contrast to garden, the six large-scale benchmark scenes observe each Gaussian in only 3.1--14.2\% of frames. A Gaussian can therefore remain unobserved for tens to over a hundred consecutive steps.

Beyond the median inflation ratio reported in the main paper, we examine the full per-Gaussian distribution of the degree-3 SH energy ratio $\|sh_3\|/\|sh_0\|$. Figure~\ref{fig:supp-bandwise} shows that, under Dense Adam, the distribution shifts toward larger values across its entire range. The observed inflation is therefore a population-level shift rather than the result of a small number of outlier Gaussians.

\begin{figure}[t]
    \centering
    \includegraphics[width=0.9\linewidth]
    {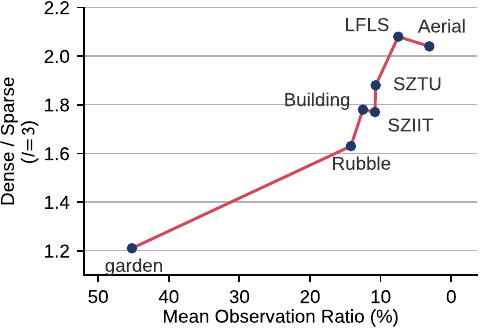}
    \caption{
    High-band SH inflation across garden and all six benchmark scenes. The Dense-to-Sparse energy ratio is higher in every benchmark scene than in garden and reaches approximately $2\times$ on LFLS and Aerial.
    }
    \label{fig:supp-dose}
\end{figure}

We repeat the measurement across all six benchmark scenes and garden using a fixed 6M-Gaussian budget. Figure~\ref{fig:supp-dose} shows that the Dense-to-Sparse high-band energy ratio increases from $1.2\times$ on \emph{garden} to $1.6$--$2.1\times$ across the benchmark scenes. LFLS and Aerial, which have the two lowest observation ratios, exhibit ratios of approximately $2\times$. These results show that the SH inflation is not specific to Rubble and is most pronounced in sparsely observed scenes.

In sparsely observed scenes, long intervals without observations create two possible sources of SH distortion under Dense Adam. First, individual updates from past gradients decay during zero-gradient steps. Over a long inactive interval, their cumulative effect could still cause the SH coefficients to drift. Second, each zero-gradient step multiplies the second-moment estimate by \mbox{$\beta_2$}, making the stored estimate smaller. When a new gradient arrives, this smaller estimate can yield a smaller denominator and a larger SH update.

We test these two mechanisms separately on LFLS with CLM (Table\mbox{~\ref{tab:supp-adam-controls}}). To test first-moment carryover, we set \mbox{$\beta_1=0$}, removing the contribution of past gradients to the first moment while allowing the second moment to decay as usual. Rendering quality stays close to the CLM baseline. To test second-moment decay, we freeze the second moment during inactive steps and keep the first-moment update rule unchanged. This allows the optimizer to retain its second-moment estimate until the next observation. PSNR rises from 24.45 to 24.51 dB, and SSIM and LPIPS also move toward the ASA results. The results point to second-moment decay as the more likely contributor to the observed quality gap.

\begin{table}[t]
\centering
\normalsize
\setlength{\tabcolsep}{4pt}
\begin{tabular}{l|c|c|c}
\textbf{Optimizer variant} & \textbf{PSNR $\uparrow$} & \textbf{SSIM $\uparrow$} & \textbf{LPIPS $\downarrow$} \\
\hline
\hline
CLM & 24.45 & 0.768 & 0.173 \\
$\beta_1=0$ & 24.44 & 0.767 & 0.173 \\
Frozen second moment & 24.51 & 0.770 & 0.171 \\
ASA & 24.53 & 0.771 & 0.171 \\
\hline
\end{tabular}
\caption{Optimizer controls on LFLS with CLM. The freeze applies to the second moment only during inactive steps.}
\label{tab:supp-adam-controls}
\end{table}

\subsection{Sparse Adam for Opacity}
\label{sec:dead_gaussian}

Opacity determines how strongly each Gaussian contributes to the rendered image. We regard Gaussians with final opacity below $1/255$ as effectively inactive. Although these Gaussians contribute negligibly to rendering, they still occupy slots in the fixed Gaussian budget and remain part of the CPU-side Dense Adam update. A large dead-Gaussian population therefore wastes both representation capacity and optimizer work.

Under Dense Adam, an unobserved Gaussian receives no current gradient, but its nonzero optimizer moments continue to update its opacity. If recent gradients have decreased opacity, these stale updates can continue suppressing the Gaussian throughout a long unobserved interval. ASA instead updates opacity only when the Gaussian is visible, preventing its optimizer state from changing the opacity without new observations. Dense updates are still retained for geometric attributes to preserve stable geometry optimization.

\begin{figure}[t]
    \centering
    \includegraphics[width=0.9\linewidth]{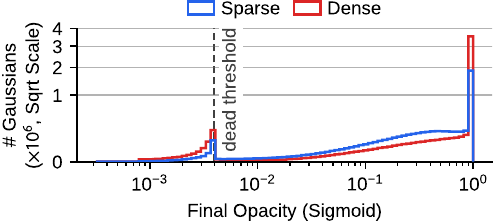}
    \caption{
    Final-opacity distribution on Rubble over four seeds, shown
    using a square-root count axis. Dense Adam leaves 7.1\% of
    Gaussians below the dead-opacity threshold ($1/255$), compared
    with 2.2\% under Sparse Adam.
    }
    \label{fig:supp-dead}
\end{figure}

Figure~\ref{fig:supp-dead} compares the final-opacity distributions produced by Dense and Sparse Adam on the Rubble scene over four seeds. Dense Adam leaves 7.1\% of Gaussians below the dead-opacity threshold, compared with only 2.2\% under Sparse Adam, corresponding to a reduction of roughly $3\times$. This opacity-side effect is distinct from SH inflation: the SH effect changes the magnitude of view-dependent coefficients, whereas the opacity effect changes how much of the Gaussian budget remains effectively active. Thus, sparse opacity updates reduce CPU optimizer work while also improving utilization of the fixed Gaussian budget.

\section{Additional Experimental Results}
\subsection{Sensitivity Study on Batch Size}
\label{sec:sensitivity_batch_size}
\begin{figure}[t]
    \centering
    \includegraphics[width=0.95\linewidth]{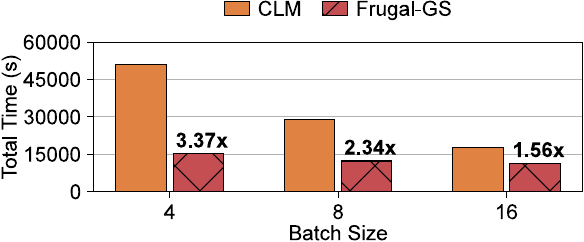}
    \caption{Total training time and speed-up comparison between the baseline CLM and our optimized method across different batch sizes on the Aerial dataset.}
    \label{fig:batch_size}
\end{figure}

Figure~\ref{fig:batch_size} shows that the relative speed-up of \name appears to decrease as the batch size increases. This apparent decrease is merely because larger batches reduce the overall update frequency, thereby shrinking the proportion of the massive update overhead in the baseline CLM. 

In contrast, as the graph clearly illustrates, our method has already effectively and drastically reduced this update overhead. Because the update cost is already minimized, scaling up the batch size yields little additional speed gain. Ultimately, this demonstrates that our approach inherently provides high efficiency, eliminating the need to forcefully increase the batch size to achieve faster training times.

\subsection{Rendering Quality Across Multiple Runs}
\label{sec:full_quality}

Tables~\ref{tab:quality_multiple_runs_clm} and~\ref{tab:quality_multiple_runs_gsscale} report the complete rendering-quality statistics corresponding to the mean results in the main paper. We report the two backends separately because they use different batching configurations and support different combinations of our techniques. CLM-based experiments use random seeds 0, 1, and 2, whereas GS-Scale-based experiments use random seeds 42, 43, and 44. Each entry reports the mean and standard deviation over the corresponding three runs.

\begin{table}[t]
\centering
\normalsize
\setlength{\tabcolsep}{2pt}
\renewcommand{\arraystretch}{1.08}
\begingroup
\small
\begin{tabular}{@{}c|l|c|c|c@{}}
\textbf{Scene}
& \textbf{Method}
& \textbf{PSNR$\uparrow$}
& \textbf{SSIM$\uparrow$}
& \textbf{LPIPS$\downarrow$} \\
\hline
\hline

\multirow{4}{*}{Rubble}
& CLM
& $26.44 \pm 0.09$
& $0.809 \pm 0.000$
& $0.146 \pm 0.000$ \\
& +LDR
& $26.34 \pm 0.31$
& $0.808 \pm 0.003$
& $0.147 \pm 0.003$ \\
& +ASA
& $26.45 \pm 0.13$
& $0.810 \pm 0.000$
& $0.146 \pm 0.000$ \\
& Ours
& $26.24 \pm 0.30$
& $0.809 \pm 0.003$
& $0.146 \pm 0.002$ \\
\hline

\multirow{4}{*}{Building}
& CLM
& $22.69 \pm 0.04$
& $0.791 \pm 0.002$
& $0.145 \pm 0.001$ \\
& +LDR
& $22.63 \pm 0.01$
& $0.789 \pm 0.003$
& $0.145 \pm 0.000$ \\
& +ASA
& $22.64 \pm 0.05$
& $0.793 \pm 0.002$
& $0.143 \pm 0.001$ \\
& Ours
& $22.67 \pm 0.04$
& $0.791 \pm 0.003$
& $0.143 \pm 0.001$ \\
\hline

\multirow{4}{*}{LFLS}
& CLM
& $24.45 \pm 0.01$
& $0.768 \pm 0.000$
& $0.173 \pm 0.000$ \\
& +LDR
& $24.36 \pm 0.04$
& $0.766 \pm 0.000$
& $0.176 \pm 0.000$ \\
& +ASA
& $24.53 \pm 0.02$
& $0.771 \pm 0.000$
& $0.171 \pm 0.000$ \\
& Ours
& $24.50 \pm 0.05$
& $0.771 \pm 0.000$
& $0.171 \pm 0.000$ \\
\hline

\multirow{4}{*}{SZIIT}
& CLM
& $26.85 \pm 0.16$
& $0.817 \pm 0.001$
& $0.137 \pm 0.000$ \\
& +LDR
& $26.60 \pm 0.14$
& $0.814 \pm 0.001$
& $0.140 \pm 0.000$ \\
& +ASA
& $26.94 \pm 0.08$
& $0.819 \pm 0.001$
& $0.136 \pm 0.000$ \\
& Ours
& $26.77 \pm 0.03$
& $0.818 \pm 0.000$
& $0.137 \pm 0.000$ \\
\hline

\multirow{4}{*}{SZTU}
& CLM
& $25.48 \pm 0.04$
& $0.852 \pm 0.000$
& $0.100 \pm 0.000$ \\
& +LDR
& $25.42 \pm 0.04$
& $0.850 \pm 0.001$
& $0.101 \pm 0.000$ \\
& +ASA
& $25.55 \pm 0.04$
& $0.854 \pm 0.000$
& $0.099 \pm 0.000$ \\
& Ours
& $25.52 \pm 0.03$
& $0.854 \pm 0.001$
& $0.100 \pm 0.000$ \\
\hline

\multirow{4}{*}{Aerial}
& CLM
& $27.95 \pm 0.02$
& $0.878 \pm 0.000$
& $0.081 \pm 0.000$ \\
& +LDR
& $27.90 \pm 0.02$
& $0.877 \pm 0.000$
& $0.083 \pm 0.001$ \\
& +ASA
& $28.28 \pm 0.01$
& $0.886 \pm 0.000$
& $0.073 \pm 0.000$ \\
& Ours
& $28.37 \pm 0.00$
& $0.888 \pm 0.000$
& $0.073 \pm 0.000$ \\
\hline
\end{tabular}
\endgroup
\caption{
Rendering quality across multiple runs on the CLM backend. Results are reported as mean $\pm$ standard deviation over three runs.
}
\label{tab:quality_multiple_runs_clm}
\end{table}

On the CLM backend, ASA consistently maintains or improves rendering quality relative to CLM across the six scenes. The differences are generally small on the more densely observed scenes, indicating that sparse opacity and SH updates do not destabilize the original optimization behavior. The benefit becomes more pronounced on Aerial: adding ASA improves PSNR from 27.95 to 28.28, SSIM from 0.878 to 0.886, and LPIPS from 0.081 to 0.073. These improvements are substantially larger than the observed run-to-run variation.

LDR alone can introduce small quality variations because it changes the temporal order in which viewpoints contribute gradients. Nevertheless, the combined LDR+ASA configuration preserves comparable quality on all scenes while providing the throughput improvements reported in the main paper. In particular, LDR+ASA achieves the best Aerial results, with a PSNR of 28.37 and an SSIM of 0.888. This shows that improving Gaussian reuse does not require sacrificing convergence quality when viewpoint diversity is explicitly preserved.

\begin{table}[t]
\centering
\normalsize
\setlength{\tabcolsep}{2pt}
\renewcommand{\arraystretch}{1.08}
\begingroup
\small
\begin{tabular}{@{}c|l|c|c|c@{}}
\textbf{Scene}
& \textbf{Method}
& \textbf{PSNR$\uparrow$}
& \textbf{SSIM$\uparrow$}
& \textbf{LPIPS$\downarrow$} \\
\hline
\hline

\multirow{2}{*}{Rubble}
& GS-Scale
& $26.22 \pm 0.05$
& $0.807 \pm 0.000$
& $0.147 \pm 0.000$ \\
& +ASA
& $26.36 \pm 0.17$
& $0.809 \pm 0.001$
& $0.147 \pm 0.000$ \\
\hline

\multirow{2}{*}{Building}
& GS-Scale
& $22.60 \pm 0.10$
& $0.791 \pm 0.001$
& $0.145 \pm 0.001$ \\
& +ASA
& $22.69 \pm 0.07$
& $0.792 \pm 0.002$
& $0.142 \pm 0.000$ \\
\hline

\multirow{2}{*}{LFLS}
& GS-Scale
& $24.30 \pm 0.12$
& $0.761 \pm 0.001$
& $0.174 \pm 0.001$ \\
& +ASA
& $24.55 \pm 0.04$
& $0.767 \pm 0.000$
& $0.170 \pm 0.000$ \\
\hline

\multirow{2}{*}{SZIIT}
& GS-Scale
& $26.64 \pm 0.03$
& $0.809 \pm 0.000$
& $0.140 \pm 0.000$ \\
& +ASA
& $26.87 \pm 0.12$
& $0.816 \pm 0.001$
& $0.137 \pm 0.001$ \\
\hline

\multirow{2}{*}{SZTU}
& GS-Scale
& $25.35 \pm 0.00$
& $0.847 \pm 0.000$
& $0.102 \pm 0.000$ \\
& +ASA
& $25.58 \pm 0.03$
& $0.852 \pm 0.000$
& $0.101 \pm 0.000$ \\
\hline

\multirow{2}{*}{Aerial}
& GS-Scale
& $27.73 \pm 0.02$
& $0.876 \pm 0.000$
& $0.082 \pm 0.000$ \\
& +ASA
& $28.35 \pm 0.03$
& $0.890 \pm 0.000$
& $0.072 \pm 0.000$ \\
\hline
\end{tabular}
\endgroup
\caption{
Rendering quality across multiple runs on the GS-Scale backend. Results are reported as mean $\pm$ standard deviation over three runs.
}
\label{tab:quality_multiple_runs_gsscale}
\end{table}

The GS-Scale results further demonstrate that the effect of ASA is not specific to the CLM backend. Applying ASA improves PSNR and SSIM on every evaluated scene, while LPIPS either improves or remains unchanged. The largest gain again occurs on Aerial, where ASA improves PSNR from 27.73 to 28.35, SSIM from 0.876 to 0.890, and LPIPS from 0.082 to 0.072. LFLS, SZIIT, and SZTU also exhibit consistent gains across the three metrics.

These results are consistent with the observation-sparsity analysis in Section~\ref{sec:sh_inflation}: scenes with longer unobserved intervals benefit more from preventing stale optimizer states from modifying opacity and SH coefficients. More broadly, the small standard deviations across both backends show that the reported improvements are not artifacts of a particular random seed. ASA therefore provides a stable, backend-independent optimization strategy, while LDR can be composed with it to improve training efficiency without introducing substantial rendering-quality degradation.

\subsection{Qualitative Rendering Comparison}
\label{sec:supp-qualitative}

\begin{figure*}[t]
    \centering
    \begin{minipage}[t]{0.49\textwidth}
        \centering
        \includegraphics[width=\linewidth]{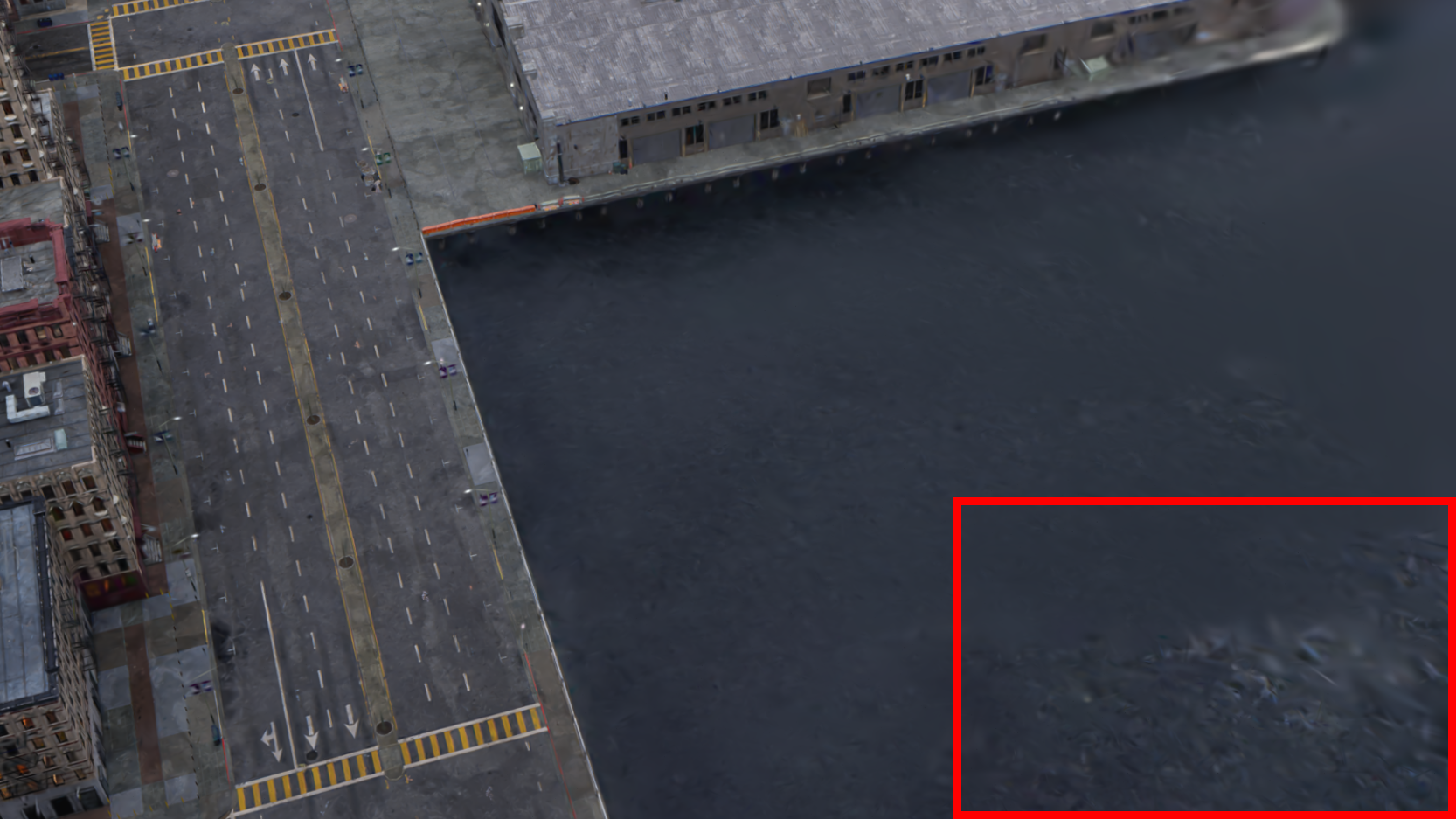}
        \textbf{(a) Dense Adam}
    \end{minipage}
    \hfill
    \begin{minipage}[t]{0.49\textwidth}
        \centering
        \includegraphics[width=\linewidth]{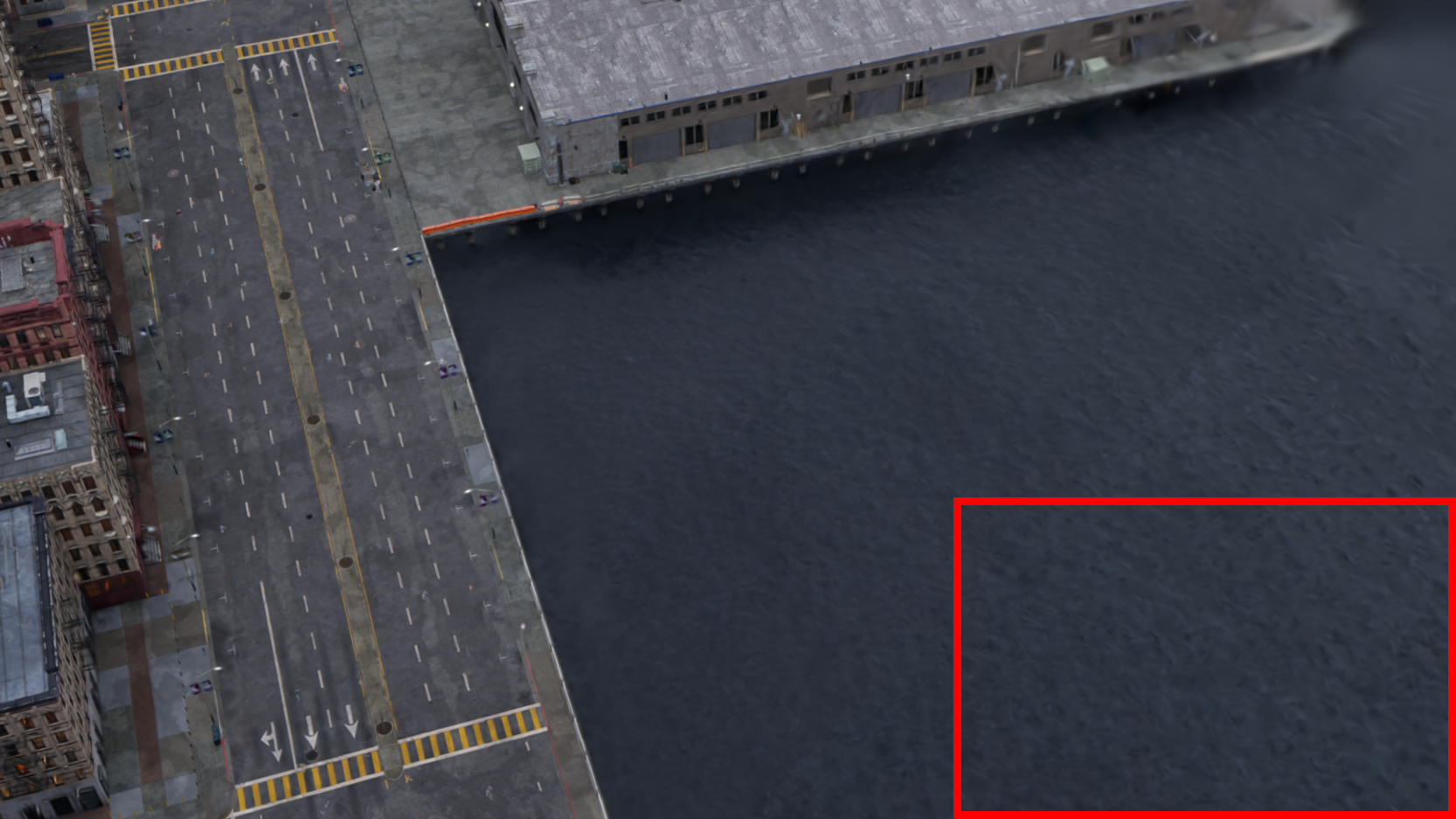}
        \textbf{(b) ASA}
    \end{minipage}
    \caption{
    Qualitative rendering comparison on the Aerial scene under the same GS-Scale training configuration. The difference is most visible in the lower-right water region: Dense Adam produces irregular streaks and patchy artifacts, whereas ASA preserves a smoother and more spatially coherent wave-like appearance.
    }
    \label{fig:supp-qualitative}
\end{figure*}

Figure~\ref{fig:supp-qualitative} compares the rendering results of Dense Adam and ASA on the Aerial scene. The difference is most apparent in the water region near the lower-right corner. Dense Adam produces irregular streaks and patchy, blob-like artifacts that interrupt the smooth spatial progression of the water surface. In contrast, ASA better preserves the continuous wave-like appearance, resulting in a smoother and more natural rendering.

As analyzed in Sections~\ref{sec:sh_inflation} and~\ref{sec:dead_gaussian}, sparse observations can cause Dense Adam to inflate high-order SH coefficients and excessively suppress opacity. The artifacts observed here are consistent with these effects, particularly because the appearance of water varies smoothly across space and viewing direction. By sparsely updating opacity and SH coefficients, ASA limits such optimizer-induced drift while retaining dense updates for geometric attributes. This comparison complements the quantitative results by showing that ASA also improves the visual coherence of challenging view-dependent regions.

\subsection{Hardware Sensitivity}
\label{sec:supp-hardware}

We evaluate two hardware configurations to examine how GPU performance and host memory bandwidth affect Frugal-GS's speedup. On Rubble, Frugal-GS achieves a \mbox{$1.11\times$} speedup over CLM on an RTX 3090 and a \mbox{$1.63\times$} speedup in a separate single-channel DDR5 configuration. On the RTX 3090, longer GPU execution leaves more time for CPU updates and CPU--GPU transfers to overlap with GPU work, limiting the end-to-end gains from reducing those costs. Replacing two 32 GB DDR5 modules with a single 32 GB module reduces host memory bandwidth, making CPU optimizer updates more costly and increasing the benefit of ASA.

\section{Detailed Evaluation Settings}
\label{app:eval_settings}

\begin{table}[t]
    \centering
    \normalsize
    \setlength{\tabcolsep}{2.5pt}
    \renewcommand{\arraystretch}{1.05}
    \begin{tabular}{@{}c|c|c|c@{}}
        \textbf{Scene}
        & \textbf{Downsample}
        & \textbf{Train / Test Views}
        & \textbf{Test Split} \\
        \hline
        \hline
        Rubble   & 4      & \(1{,}657 / 21\)  & \(i \bmod 83 = 0\) \\
        Building & 4      & \(1{,}920 / 20\)  & \(i \bmod 97 = 0\) \\
        LFLS     & 3.4175 & \(970 / 108\)     & \(i \bmod 10 = 0\) \\
        SZIIT    & 3.4175 & \(1{,}093 / 122\) & \(i \bmod 10 = 0\) \\
        SZTU     & 3.4175 & \(1{,}350 / 150\) & \(i \bmod 10 = 0\) \\
        Aerial   & 1.2    & \(5{,}621 / 741\) & \(i > 5{,}620\)    \\
        \hline
    \end{tabular}
    \caption{
    Scene-specific image and split settings shared by the rendering-quality and throughput evaluations. Downsample denotes the image-resolution divisor. Camera index \(i\) is the zero-based index after sorting cameras by image name.
    }
    \label{table:scene_eval_settings}
\end{table}

All methods are trained for 200K training-view presentations, and rendering quality is evaluated using the final model. CLM-based methods use a batch size of 8, implemented as eight image-wise micro-batches followed by a single optimizer update, whereas GS-Scale-based methods use a batch size of 1, following their respective optimized implementations. Unless otherwise specified, single-run CLM-based and GS-Scale-based experiments use random seeds 0 and 42, respectively. Following Grendel~\cite{grendel}, CLM scales the learning rate and Adam momentum coefficients for a batch size of \(B\) as \(\eta_B=\sqrt{B}\eta_1\) and \(\beta_{i,B}=\beta_{i,1}^{B}\), respectively. Our implementation additionally scales the Adam epsilon as \(\epsilon_B=\epsilon_1/\sqrt{B}\). GS-Scale uses \mbox{$\beta_1=0.9$} and \mbox{$\beta_2=0.999$}.

We use spherical harmonics up to degree 3, progressively activating one additional degree every 1K image-level iterations, and optimize the photometric objective \(\mathcal{L}=0.8\mathcal{L}_{1}+0.2(1-\mathrm{SSIM})\). A fixed black background is used. The nominal learning rates for the DC and higher-order spherical-harmonic coefficients, opacity, and rotation are \(2.5\times10^{-3}\), \(1.25\times10^{-4}\), \(5\times10^{-2}\), and \(1\times10^{-3}\), respectively. Following the scene-specific training setup of GS-Scale~\cite{gsscale}, we use the same position and scale learning rates for all compared methods. For Rubble, LFLS, SZIIT, and SZTU, the nominal position learning rate is exponentially decayed from \(1.6\times10^{-5}\) to \(1.6\times10^{-7}\) over the 200K training schedule, and the scale learning rate is \(5\times10^{-3}\). For Building and Aerial, the corresponding values are \(8\times10^{-6}\), \(8\times10^{-8}\), and \(2.5\times10^{-3}\), respectively.

For all comparisons, we use the Gaussian growth and relocation procedure of 3DGS-MCMC~\cite{3dgsmcmc}. Refinement begins after iteration 500, is performed every 100 image-level iterations, and ends at iteration 25K. Gaussians with opacity below 0.005 are treated as relocation candidates. For each scene, the same target Gaussian budget is used for all compared variants. All remaining backend-specific settings are kept unchanged across variants.

ASA introduces no additional scalar hyperparameter: sparse Adam updates are applied only to opacity and spherical-harmonic coefficients, while position, scale, and rotation retain dense Adam updates.

After training, the rendered and ground-truth RGB images are clamped to \([0,1]\). PSNR, SSIM, and LPIPS are computed independently for each held-out view and then arithmetically averaged over the full test set. LPIPS is computed using the AlexNet backbone.

\section{LDR Algorithm Details}
\label{app:ldr_algorithm_details}

LDR estimates visibility by frustum culling the initial Gaussians. It checks viewpoint diversity only if the candidate shares at least 10\% of the reference view's visible Gaussians. We use a window size of \mbox{$W=15$} and a diversity threshold of \mbox{$\tau=0.1$}.

Before training, LDR constructs eight orderings from evenly spaced starting views. Each ordering visits every training view once. We include the reversal of each ordering, then shuffle and concatenate the 16 orderings into a fixed schedule reused throughout training.

Following GS-Scale\mbox{~\cite{gsscale}}, Aerial is initialized from the provided PLY point cloud. Since the resulting initial Gaussian set is substantially larger than those of the other scenes, constructing the image order using all initial Gaussians incurs considerable runtime and memory overhead. We therefore randomly sample 10\% of the initial Gaussians only for order construction. This subsampling does not affect training, which uses the complete point-cloud initialization and a target budget of 40M Gaussians. With this subsampling, LDR preprocessing accounts for 4.79\% of the end-to-end training time on Aerial, our largest scene.

\end{document}